\documentclass[letterpaper]{article} 
\usepackage{aaai2027}  
\usepackage[hyphens]{url}  
\usepackage{graphicx} 
\usepackage{natbib}  
\usepackage{caption} 
\usepackage{algorithm}
\usepackage{algorithmic}

\usepackage{newfloat}
\usepackage{listings}
\DeclareCaptionStyle{ruled}{labelfont=normalfont,labelsep=colon,strut=off} 
\floatstyle{ruled}
\newfloat{listing}{tb}{lst}{}
\floatname{listing}{Listing}

\usepackage{booktabs}

\newcommand{\ul}[1]{\underline{#1}}
\usepackage{amsmath,amssymb}
\DeclareMathOperator*{\argmin}{arg\,min}
\usepackage{subcaption}
\usepackage{makecell}
\usepackage{xr}

\title{FAIRER: False-Negative Mining with Representation-based Classifiers and Raw-signal Priors for Multi-sensor Time Series Contrastive Learning}

\author {
    Mengyu Huang\textsuperscript{\rm 1}\corresponding,
    Selpi\textsuperscript{\rm 1}
}
\affiliations {
    \textsuperscript{\rm 1}Department of Computer Science and Engineering, Chalmers University of Technology and University of Gothenburg \\
    mengyuh@chalmers.se, selpi@chalmers.se
}

\begin{document}

\maketitle

\begin{abstract}

Due to high annotation costs, contrastive learning is widely used to learn representations from unlabelled multi-sensor time series data. However, temporal, intra-sensor, and inter-sensor contrastive methods often overlook the false-negative problem where the assigned  "negatives" actually share similar semantic patterns with "anchors". Existing methods either rely on evolving representation similarities or on property-specific raw-signal priors, limiting reliable false-negative selection. Therefore, we propose a \textbf{fa}lse-negative m\textbf{i}ning method using \textbf{re}presentation-based classifiers and \textbf{r}aw-signal priors (\textbf{FAIRER}). FAIRER uses representation-based binary classifiers for each contrastive objective to identify potential false negatives, avoiding fixed similarity thresholds. A computationally lightweight raw-signal prior is also introduced to provide representation-independent evidence. By requiring agreement between the classifier and signal-level prior decisions, FAIRER enables lower-risk false-negative attraction. Experiments on public multi-sensor time series datasets show that FAIRER outperforms state-of-the-art false-negative handling approaches. 
Codes are available in $\mathrm{github.com/HuangMengyu/FAIRER\_AAAI2027}$. 
\end{abstract}


\section{Introduction}

Multi-sensor time series data are ubiquitous in various domains such as medicine, psychology, and mechanical engineering~\cite{wang_deep_2026}. 
In multi-sensor time series representation learning, data labelling often requires domain expertise and comes with high costs, making contrastive learning a promising self-supervised alternative to supervised learning. By attracting "positive" pairs and repelling "negative" pairs, contrastive learning allows the model to extract meaningful features solely from the inherent data structure. However, without ground-truth semantic labels, some negative samples may be semantically related to the anchor, which are called false negatives~\cite{huynh_boosting_2022, chen_incremental_2022}. Repelling such false negatives can prevent the model from learning fine-grained semantic features and produce inaccurate gradient updates~\cite{wang_understanding_2021}.

\begin{figure}
    \centering
    \includegraphics[width=0.95\columnwidth]{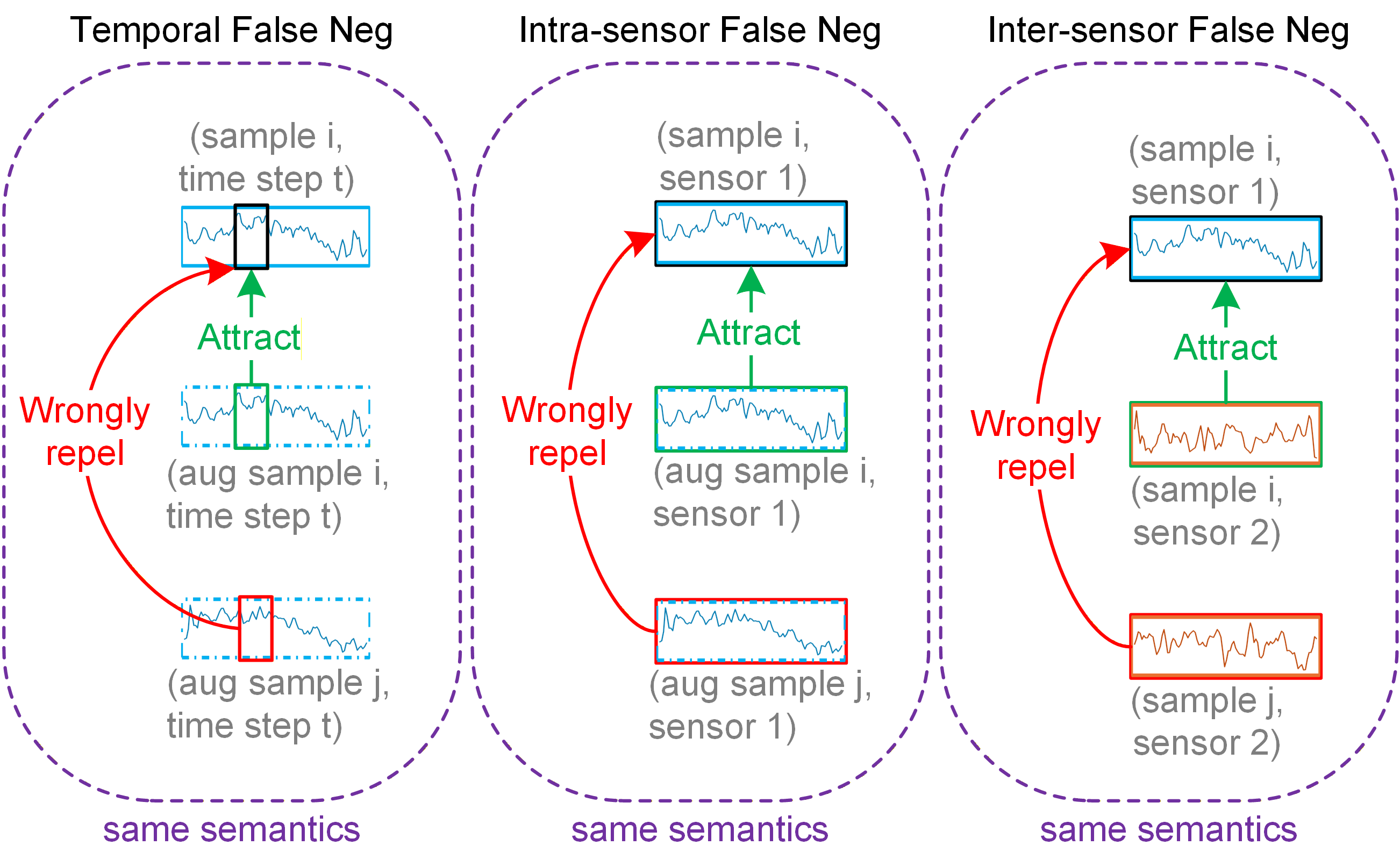}
    \caption{False negatives in temporal, intra-sensor, and inter-sensor contrastive learning.}
    \label{fig:FN}
\end{figure}

\begin{figure*}
    \centering
    \includegraphics[width=0.95\linewidth]{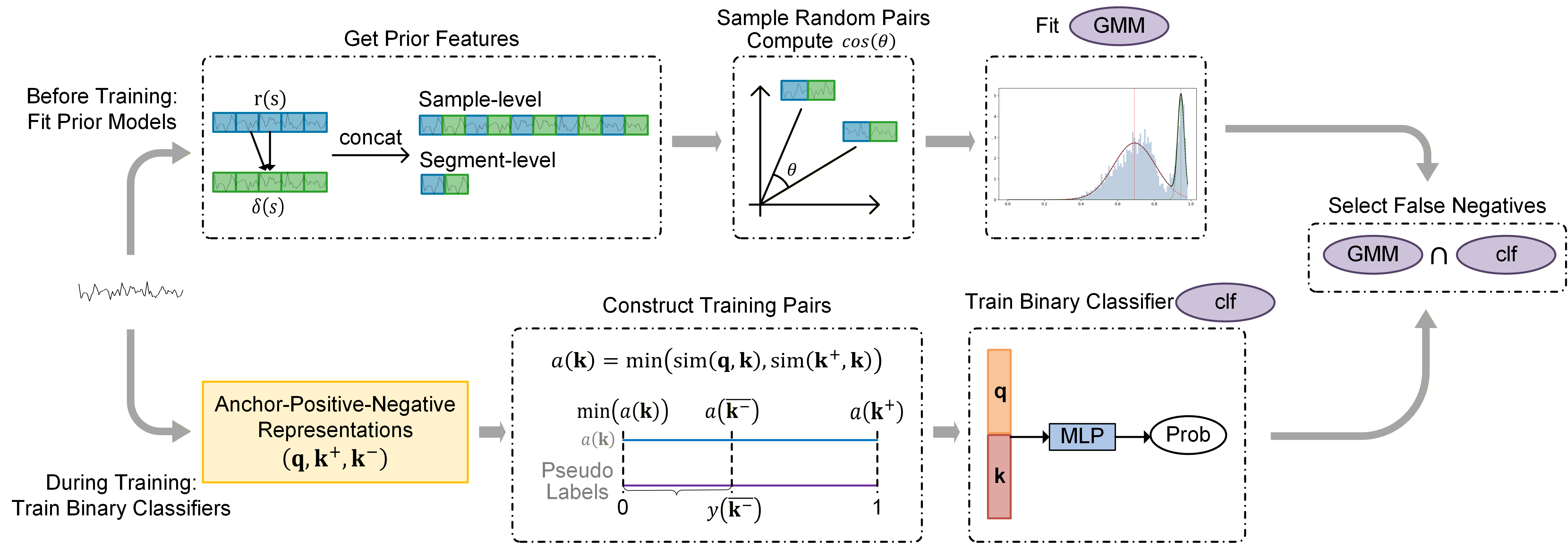}
    \caption{Overview of the proposed FAIRER framework. The prior branch extracts raw-signal statistics and fits prior-based Gaussian Mixture Models (GMM) on prior similarities before training, while the representation branch trains module-specific binary classifiers based on pseudo-labelled training pairs during training. Candidate negatives are selected as false negatives only when both the GMM probabilities and classifier predictions agree.}
    \label{fig:our_FN}
\end{figure*}

Although intra-sensor false-negative situation where augmented views of different but semantically related samples are wrongly repelled (Fig.~\ref{fig:FN} middle) has been extensively studied~\cite{huynh_boosting_2022, xu_contrastive_2024, zheng_adaptive_2024}, multi-sensor time series learning broadens this problem to temporal and inter-sensor contrastive objectives.
TS-TCC-style temporal contrastive methods~\cite{wu_multi-view_2024,eldele_self-supervised_2023, eldele_time-series_2021} learn temporal variations by using same-time-step views of the same sample as positives and those from different samples as negatives. However, false negatives arise when different samples share similar temporal patterns (Fig.~\ref{fig:FN} left).
Likewise, inter-sensor contrastive learning treats two sensor features of the same sample as positive pairs and features from different samples as negatives. However, different samples may represent the same event or activity (Fig.~\ref{fig:FN} right). 
Existing methods are primarily developed for intra-sensor contrasting without jointly addressing temporal, intra-sensor, and inter-sensor false negatives.

Previous false-negative mining methods mainly rely on pairwise representation similarity, especially with fixed-value thresholds and top-$K$ rules~\cite{huynh_boosting_2022,xu_contrastive_2024}. Such methods have the advantage of adapting to the evolving representation space during training. However, uniformly fixed-valued rules may not adapt to variations across anchors and mini-batches because anchor-specific positive similarities correspond to different false-negative similarity ranges and batch composition affects the number of false negatives for each anchor. Meanwhile, continuously evolving representations can make the comparison unreliable, as high similarity may arise from hard-negative pairs~\cite{kim_falcon_2026}, noisy augmentations, or representation bias rather than true semantic similarity. 

These ambiguities cannot be resolved with representation alone, hence raw-signal priors such as stationarity test~\cite{wu_statiocl_2024} and dynamic time warping~\cite{lee_soft_2024} are used to provide representation-independent evidences that are unaffected by optimisation dynamics. These raw-signal priors are natural for time series data, where signal statistics are commonly used to characterize signal patterns. However, they capture only specific signal properties and may not fully reflect semantic relatedness. Moreover, computing such priors over all training data can be computationally expensive, particularly when the dataset is large and pairwise comparisons are required. 

These limitations suggest that neither representation-based evidence nor raw-signal priors should be trusted alone. To avoid harmful attraction, false-negative selection should be conservative because mistakenly attracting true negatives introduces incorrect positive supervision and may degrade representation learning.
Therefore, we develop FAIRER (Fig.~\ref{fig:our_FN}), a conservative agreement-based false-negative attraction framework leveraging the strengths of both representation-level evidence and raw-signal priors. 
Rather than maximizing false-negative coverage, FAIRER uses a lower-risk strategy that reassigns a negative only when both evidence sources agree.
FAIRER operates on generic anchor-positive-negative contrastive tuples, so it can be jointly applied to temporal, intra-sensor, and inter-sensor contrastive objectives. 

Our main contributions are as follows:

\begin{itemize}
    \item We propose FAIRER, a conservative agreement-based framework for false-negative handling across temporal, intra-sensor, and inter-sensor contrastive objectives.
    \item We design module-specific binary classifiers to identify false-negative candidates from learned representations, avoiding fixed-valued selection rules.
    \item We introduce computationally lightweight raw-signal prior models with Gaussian mixture models over signal statistics to provide representation-independent false-negative likelihoods.
\end{itemize}

\section{Related Work}

\subsection{Contrastive Learning for Multi-sensor Time Series}

Temporal, intra-sensor, and inter-sensor contrastive learning are commonly used for multi-sensor time series data.

Temporal contrastive learning learns the temporal dynamics by constructing positive pairs with adjacent segment pairs~\cite{kiyasseh_clocs_2021, luo_time_2023, shamba_contrast_2025}, neighbouring segment pairs~\cite{tonekaboni_unsupervised_2021}, or same-time-step representations in two augmented views~\cite{yue_ts2vec_2022, liu_timesurl_2024}. TS-TCC~\cite{eldele_time-series_2021}, CA-TCC~\cite{eldele_self-supervised_2023}, and TFCC~\cite{wu_multi-view_2024} learn temporal context by predicting future features across augmented views.

Intra-sensor contrastive learning uses two augmented views of the same sample as positives and views of different samples as negatives~\cite{chen_simple_2020,liu_focal_2023,wu_multi-view_2024,zhang_self-supervised_2022,luo_time_2023,eldele_time-series_2021}. Similarly, inter-sensor contrastive learning treats features from different sensors of the same sample as positives and features of different samples as negatives~\cite{kiyasseh_clocs_2021, liu_focal_2023,guo_multi-scale_2025,wu_multi-view_2024,zhang_self-supervised_2022,xia_ts2act_2023}. Other approaches generate augmented samples through mixing-up two samples~\cite{wickstrom_mixing_2022}, using clustering to construct contrastive pairs~\cite{peng_cross-domain_2024}, or using graph contrasting to model sensor correlations~\cite{wang_graph_2024}.

Although effective for representation learning, these approaches typically form negative pairs based on different sample, time-step, or sensor identities without considering semantic relatedness. Consequently, semantically similar instances may be incorrectly treated as negatives.

\subsection{False-Negative Handling}

Most existing approaches identify false-negative samples from the learned representation space, using top-$K$ absolute or relative representation similarities~\cite{huynh_boosting_2022,li_negative_2026,xu_contrastive_2024} or similarity quantiles~\cite{balmaseda_discovering_2025}. Beyond fixed similarity rules, other methods estimate Bayesian false-negative probabilities from similarity distributions~\cite{li_your_2023}, learn similarity-derived pseudo-label distributions through instance graphs~\cite{jin_time_2025}, or use clustering to derive same-class false negatives~\cite{chen_incremental_2022,wang_negative_2023,meng_mhccl_2023}. However, using representation similarity as the sole selection signal can be unreliable during training. Fixed rules are sensitive to hyperparameters and mini-batch composition, while distribution-, graph-, or clustering-based strategies may still inherit errors from intermediate representations. 

For time series data, recent methods incorporate statistical priors from raw signals independent of representation learning. StatioCL~\cite{wu_statiocl_2024} estimates stationarity with Augmented Dickey-Fuller test~\cite{mushtaq_2011_augmented}, while SoftCLT~\cite{lee_soft_2024} uses Dynamic Time Warping as a pairwise similarity reference. SleepPriorCL~\cite{zhang_sleeppriorcl_2021} uses sleep-specific EEG rhythm-energy features for positive mining and adaptive temperature assignment. However, these priors focus on specific signal characteristics and may not fully reflect semantic relatedness.

FAIRER combines representation-level classifiers with stable raw-signal priors to mitigate these limitations,  using an agreement rule to decide false-negative attraction.

\section{Method}

\subsection{Contrastive Learning Backbone}

\begin{figure}
    \centering
    \includegraphics[width=\linewidth]{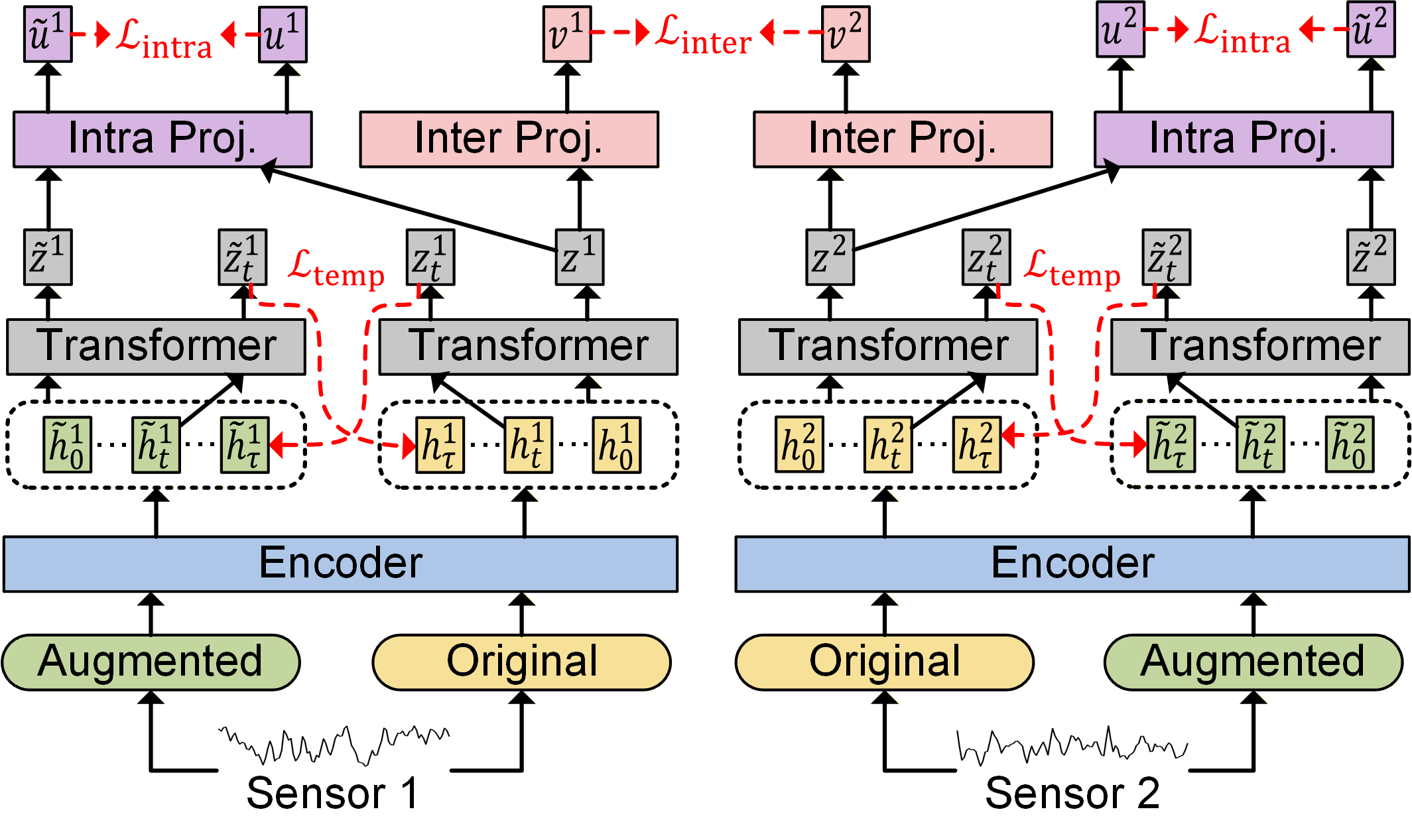}
    \caption{Contrastive learning backbone.}
    \label{fig:contrastive_backbone}
\end{figure}

We use a contrastive backbone with temporal, intra-sensor, and inter-sensor modules for FAIRER, as shown in Fig.~\ref{fig:contrastive_backbone}.

\subsubsection{Problem Formulation}

Assume that we have $N$ unlabelled samples $\mathcal{X} = \{x_1, x_2, \dots, x_N\}$ and each $x_n$ is constructed with $M$ different sensors $x_n = \{x_n^{1}, x_n^{2}, \dots, x_n^{M}\}$.
Within each batch of size $B$, augmentation is applied to $x_n^m$ to obtain the augmented input $\tilde{x}_n^m$, and the augmentation approach is randomly selected from the following methods: scaling, jittering, and random masking.
For each sensor $m$, the original input $x_n^m$ and its augmented view $\tilde{x}_n^m$ are first encoded by the sensor-specific encoder $\mathcal{E}^m$:
$ h_n^m = \mathcal{E}^m(x_n^m), \tilde{h}_n^m = \mathcal{E}^m(\tilde{x}_n^m)$.
The encoded features are then passed through a second-level Transformer encoder $\mathcal{T}^m$: $z_n^m = \mathcal{T}^m(h_n^m), \tilde{z}_n^m = \mathcal{T}^m(\tilde{h}_n^m)$. The Transformer features are further passed to intra-sensor and inter-sensor projectors $\mathcal{G}_\mathrm{intra}^m$ and $\mathcal{G}_\mathrm{inter}^m$ to extract corresponding features $u_{n}^m = \mathcal{G}_\mathrm{intra}^m(z_n^m)$ and $v_{n}^m = \mathcal{G}_\mathrm{inter}^m(z_n^m)$.

\subsubsection{Contrastive learning}

We define a generic contrastive tuple $(\mathbf{q}_n, \mathbf{k}_n^+, \mathcal{K}_n^-)$, where $\mathbf{q}_n$ is an anchor representation, $\mathbf{k}_n^+$ is its positive representation, and $\mathcal{K}_n^-$ is the corresponding set of negative representations.
Given a set of contrastive tuples
$\mathcal{C}=\{(\mathbf{q}_n, \mathbf{k}_n^+, \mathcal{K}_n^-)\}_{n=1}^{B}$, the contrastive loss (InfoNCE) is defined as
{\small
\begin{equation}
\mathcal{L}_{\mathrm{NCE}}(\mathcal{C})
=-\frac{1}{B}\sum_{n=1}^{B}\log\frac{s_\tau(\mathbf{q}_n, \mathbf{k}_n^+)}{s_\tau(\mathbf{q}_n, \mathbf{k}_n^+)+ \displaystyle\sum_{\mathbf{k}^-\in\mathcal{K}_n^-} s_\tau(\mathbf{q}_n, \mathbf{k}^-)
}
\end{equation}
}
where
$s_\tau(\mathbf{u}, \mathbf{v})=\exp\left(\operatorname{sim}(\mathbf{u}, \mathbf{v}) / \tau\right)$,
$\operatorname{sim}(\mathbf{u}, \mathbf{v})=\frac{\mathbf{u}^{\top}\mathbf{v}}
{\|\mathbf{u}\|\|\mathbf{v}\|}$, and $\tau$ is the temperature hyperparameter. 

\subsubsection{Contrastive Learning Modules}

Three contrastive learning modules are employed with different contrastive tuple constructions.
\begin{enumerate}
    \item Temporal: Given a randomly sampled time step $t$ and a prediction horizon $L$, for each target time step $\gamma \in \{t+1, \ldots, t+L\}$, a time-specific projector $\mathcal{G}_\gamma^m$ maps representation prefix $z_{n,1:t}^m$ to the prediction $\hat{z}_{n,\gamma}^m = \mathcal{G}_\gamma^m(z_{n,1:t}^m)$ for $\tilde{h}_{n,\gamma}^m$. Symmetrically, prefix $\tilde{z}_{n,1:t}^m$ and its prediction $\hat{\tilde{z}}_{n,\gamma}^m$ are used to predict $h_{n,\gamma}^m$. Contrastive tuples are constructed as $\mathcal{C}_{\mathrm{tmp}, \gamma}^{m, \mathrm{ori}}=\{(\hat{z}_{n,\gamma}^m, \tilde{h}_{n,\gamma}^m, \{\tilde{h}_{n',\gamma}^m\}_{n' \neq n})\}_{n=1}^B$ and $\mathcal{C}_{\mathrm{tmp},\gamma}^{m, \mathrm{aug}}=\{(\hat{\tilde{z}}_{n,\gamma}^m, h_{n,\gamma}^m, \{h_{n',\gamma}^m\}_{n' \neq n})\}_{n=1}^B$ to have
    {\small
    \begin{equation}
        \mathcal{L}_\mathrm{temp} = \frac{1}{2ML} \sum_{m=1}^M \sum_{l=t+1}^{t+L}(\mathcal{L}_{\mathrm{NCE}}(\mathcal{C}_{\mathrm{tmp}, l}^{m, \mathrm{ori}}) + \mathcal{L}_{\mathrm{NCE}}(\mathcal{C}_{\mathrm{tmp},l}^{m, \mathrm{aug}}))
    \end{equation}
    }
    \item Intra-sensor:   Constructing contrastive tuple as  $\mathcal{C}_\mathrm{intra}^m=\{(u_{n}^m, \tilde{u}_{n}^m, \{\tilde{u}_{n'}^m\}_{n' \neq n})\}_{n=1}^B$, we have
    {\small
    \begin{equation}
        \mathcal{L}_\mathrm{intra} = \frac{1}{M} \sum_{m=1}^M \mathcal{L}_{\mathrm{NCE}}(\mathcal{C}_\mathrm{intra}^m)
    \end{equation}
    }
    \item Inter-sensor: Constructing contrastive tuple as $\mathcal{C}_\mathrm{inter}^{m,m'}=\{(v_{n}^m, v_{n}^{m'}, \{v_{n'}^{m'}\}_{n' \neq n})\}_{n=1}^B$, we have
    {\small
    \begin{equation}
    \mathcal{L}_{\mathrm{inter}}=\frac{1}{M(M-1)}\sum_{m=1}^{M}\sum_{\substack{m'=1 \\ m'\neq m}}^{M}\mathcal{L}_{\mathrm{NCE}}(\mathcal{C}_{\mathrm{inter}}^{m,m'})
    \end{equation}
    }
\end{enumerate}

\subsection{False-Negative Handling}

\subsubsection{Representation-based False-negative Detector}

To identify false-negative candidates without relying on a fixed similarity threshold, we use two-layer multi-layer perceptron (MLP) binary classifiers to estimate the likelihood that a candidate pair is a false negative. Because different contrastive learning modules model different relationships, each temporal, intra-sensor, and inter-sensor contrastive learning module trains its own binary classifier.

To avoid selecting candidate negatives that are similar to the anchor but dissimilar to its positive sample, we consider the closeness of a candidate negative to both the anchor and its positive sample. For each anchor $\mathbf{q}_n$, positive sample $\mathbf{k}_n^+$, and candidate negative
$\mathbf{k}\in\mathcal{K}_n^-$, we define the closeness score $a_n(\mathbf{k})=\mathrm{min}(\mathrm{sim}(\mathbf{q}_n,\mathbf{k}), \mathrm{sim}(\mathbf{k}_n^+,\mathbf{k}))$. Without ground-truth semantic labels, the closeness score serves as a proxy for semantic relatedness and is used to construct pseudo-labels for binary classifier training.

In every batch, the positive pair $(\mathbf{q}_n,\mathbf{k}_n^+)$ is selected as the designated pair with pseudo-label $1$. 
As the least-close candidate is unlikely to be semantically related to the anchor-positive pair, the negative sample $\mathbf{k}_{n,0}^- = \argmin_{\mathbf{k}\in\mathcal{K}_n^-} a(\mathbf{k})$ is chosen to form the designated pair $(\mathbf{q}_n, \mathbf{k}_{n,0}^-)$ with pseudo-label $0$. To provide softer supervision between these two extremes, we also randomly sample a candidate negative $\bar{\mathbf{k}}_n^- \in \mathcal{K}_n^-$ to form a training pair $(\mathbf{q}_n, \bar{\mathbf{k}}_n^-)$. To account for varying similarity ranges across anchors, we define the pseudo-label for $\bar{\mathbf{k}}_n^-$ as $y_n(\bar{\mathbf{k}}_n^-) = (a_n(\bar{\mathbf{k}}_n^-)-a_n(\mathbf{k}_{n,0}^-))/(a_n(\mathbf{k}_n^+)-a_n(\mathbf{k}_{n,0}^-))$. To ensure a valid soft target for binary cross-entropy, $y_n(\bar{\mathbf{k}}_n^-)$ is clipped to the interval $[0,1]$. Because these soft targets are derived from an evolving representation space, we conservatively sample only one intermediate negative per anchor to limit the influence of noisy pseudo-labels and resample this intermediate negative across epochs to increase candidate coverage.

During training, the representations of each candidate pair are concatenated and fed into the binary classifiers. The classifiers are optimised using cross-entropy loss with the constructed pseudo-labels. With such training data construction, the classifiers are encouraged to assign higher probabilities to pairs that resemble true positive pairs and lower probabilities to likely negative pairs.

\subsubsection{Prior-based Regulation}

In order to complement the representation-based binary classifiers, we introduce statistical priors computed from raw signals, providing data-derived evidence independent of the learned representation space.

Specifically, every time series sample is segmented into shorter segments $\{x_{1}^m,x_{2}^m,\dots, x_ {S}^m\}$ where $S$ is the total number of segments and sample index $n$ is omitted. Then, the logarithm of the root mean square (RMS) of each segment is computed per channel $r^{m,c}(s) = \log(\sqrt{\frac{1}{W} \sum_{w=1}^W(x_{s,w}^{m, c})^2})$ where $c$ is the channel index, $s$ is the segment index, and $W$ is the segment length. Such log-RMS feature provides a compact measure of a signal’s average power while compressing large amplitude variations, making it useful for comparing signal intensity across samples and segments. To encode changes between adjacent segments, $\delta^{m,c}(s)=r^{m,c}(s)-r^{m,c}(s-1)$ is computed for every segment to model the transition across segments, and $\delta^{m,c}(1)=0$ to make sure the $\delta$ prior will have the same number of segment features as the log-RMS ones. Concatenating the priors, we get finer-grained segment-level prior features for temporal contrastive learning $\mathbf{P}_{seg}^m(s) = [r^{m,1}(s), \ldots, r^{m,C_m}(s), \delta^{m,1}(s), \ldots, \delta^{m,C_m}(s)]$ where $C_m$ is the number of channels in sensor $m$, and sample-level prior features $\mathbf{P}_{sam}^m = [\mathbf{P}_{seg}^m(1), \mathbf{P}_{seg}^m(2),\ldots,\mathbf{P}_{seg}^m(S)]$ for intra-sensor and inter-sensor contrastive learning.

Before model training, we randomly sample $N_{\mathrm{pair}}$ pairs to estimate the prior-based false-negative likelihood. This avoids constructing a full pairwise similarity matrix over the training set and reduces prior pre-computation. Sample-level pairs from the corresponding sensor are used for intra-sensor and inter-sensor contrastive learning, while segment-level pairs are used for temporal contrastive learning. For each pair, we compute the corresponding features and measure their cosine similarity. The resulting prior similarities form a one-dimensional distribution, on which we fit two-component Gaussian Mixture Models (GMM) for each feature level and sensor using the expectation–maximization algorithm~\cite{dempster_maximum_1977}. Because GMMs are fitted once before training and then kept fixed, the prior models provide stable, representation-independent evidence with low pre-computation costs. 

The GMM naturally separates each prior-similarity distribution into low- and high-similarity regimes. Assuming that false negatives exhibit higher prior similarity than true negatives, we use the posterior responsibility of the higher-mean component as the prior-based false-negative likelihood. 
This likelihood is computed from sample-level prior similarities for intra- and inter-sensor contrast, and from segment-level prior similarities for temporal contrast after mapping each contrasted time step to its corresponding signal segment. For temporal and intra-sensor contrast, we use the GMM of the corresponding sensor. For inter-sensor contrast, we use the GMM of the modality providing the positive sample $\mathbf{k}_n^+$ and negative set $\mathcal{K}_n^-$ to score each positive--negative pair.


\subsubsection{False-Negative Selection}

Representation-based and prior-based false-negative probabilities are combined to determine which candidate negatives should be reassigned. Because the two approaches capture complementary information and are subject to different sources of uncertainty, we adopt a conservative agreement strategy in which a candidate is selected only when both models assign it a high false-negative likelihood. Specifically, given binary classifier prediction $p_{\mathrm{clf}}(\mathbf{q}_n,\mathbf{k})$ and the posterior responsibility under the higher-mean GMM component $p_{\mathrm{GMM}}(\mathbf{q}_n,\mathbf{k})$, a negative sample is selected as potential false negative only when both conditions $p_{\mathrm{clf}}(\mathbf{q}_n,\mathbf{k}) > (1 - p_{\mathrm{clf}}(\mathbf{q}_n,\mathbf{k}))$ and $p_{\mathrm{GMM}}(\mathbf{q}_n,\mathbf{k}) > (1 - p_{\mathrm{GMM}}(\mathbf{q}_n,\mathbf{k}))$ are satisfied.

Selected candidate false negatives are removed from the negative set and reassigned as weighted positive pairs. We use the prior-based GMM probability rather than binary classifier probability as the attraction weight $w(\mathbf{q}_n,\mathbf{k}) = p_{\mathrm{GMM}}(\mathbf{q}_n,\mathbf{k})$. Because the classifier prediction depends on the evolving representations, using it as the weight could reinforce selection errors such that an incorrectly selected true negative may receive strong attraction, become more similar to the anchor, and consequently obtain an even higher classifier probability in subsequent iterations. We also avoid uniform weighting with $w(\mathbf{q}_n,\mathbf{k})=1$, as it would treat all selected candidates equally despite uncertainty in the selection process. The GMM probability computed from fixed raw-signal priors before training provides a more stable and representation-independent weighting signal.

With the weighted false-negative attraction, we have 
$\mathcal{L}^{\mathrm{FN}}_\mathrm{temp}$, $\mathcal{L}^{\mathrm{FN}}_\mathrm{intra}$, and $\mathcal{L}^{\mathrm{FN}}_\mathrm{inter}$ with the new InfoNCE loss

{\small
\begin{equation}
\mathcal{L}_{\mathrm{NCE}}^{\mathrm{FN}}(\mathcal{C})
=
-\frac{1}{B}\sum_{n=1}^{B}
\log
\frac{\mathcal{Z}_{n}^{+}}
{\mathcal{Z}_{n}^{+}+\mathcal{Z}_{n}^{-}},
\end{equation}
}

where
{\small
\begin{align}
\mathcal{Z}_{n}^{+}
&=
s_{\tau}(\mathbf{q}_n,\mathbf{k}_n^{+})
+
\sum_{\mathbf{k}\in\mathcal{K}_n^{\mathrm{FN}}}
w(\mathbf{q}_n,\mathbf{k})
s_{\tau}(\mathbf{q}_n,\mathbf{k}), \\
\mathcal{Z}_{n}^{-}
&=
\sum_{\mathbf{k}^{-}\in\mathcal{K}_n^{\mathrm{R}}}
s_{\tau}(\mathbf{q}_n,\mathbf{k}^{-}), \qquad
\mathcal{K}_n^{\mathrm{R}}
=
\mathcal{K}_n^{-}\setminus\mathcal{K}_n^{\mathrm{FN}}.
\end{align}
}
Here, $\mathcal{K}_n^{\mathrm{FN}}$ denotes the set of selected candidate false negatives, and $\mathcal{K}_n^{\mathrm{R}}$ denotes the remaining negatives.

\subsection{Training Strategy}

The model is pre-trained in a self-supervised manner and then fine-tuned in a supervised manner.

Since false-negative handling depends on meaningful representations and reasonably trained binary classifiers, we warm up the model before applying false-negative handling. During the warm-up period, the vanilla contrastive learning backbone is applied with
\begin{equation}
\mathcal{L}_{\mathrm{warm-up}} = \lambda_1 \mathcal{L}_\mathrm{temp} + \lambda_2 \mathcal{L}_\mathrm{intra} + \lambda_3 \mathcal{L}_\mathrm{inter}
\end{equation}
After the warm-up period, the false-negative handling approach is applied and the total loss of pre-training becomes
\begin{equation}
\mathcal{L}_{\mathrm{FN}} = \lambda_1 \mathcal{L}^{\mathrm{FN}}_\mathrm{temp} + \lambda_2 \mathcal{L}^{\mathrm{FN}}_\mathrm{intra} + \lambda_3 \mathcal{L}^{\mathrm{FN}}_\mathrm{inter}
\end{equation}
During pre-training, the binary classifiers are trained alongside the contrastive backbone but optimised with a separate optimiser using cross-entropy loss to avoid interference with contrastive learning optimisation. 

During fine-tuning, the transformer features from all sensors are concatenated and passed to a MLP classifier to get the classification results. The classifier is trained using the standard cross-entropy loss.

\section{Experiments and Results}

\subsection{Experiment Setup}

\subsubsection{Datasets} 
To assess our model, we use three multi-sensor time series datasets, SleepEDFx~\cite{kemp_analysis_2000, goldberger_physiobank_2000}, UCI-HAR~\cite{anguita_APD_2013}, and PAMAP2~\cite{reiss_IntroducingAN_2012}. 
The summary of these datasets is given in Table~\ref{tab:dataset_setting} and further details on the datasets are given in Supplementary Material (Supp.) Sec.~\ref{sec:datasets}. 
For SleepEDFx and UCI-HAR, we use 5-fold cross-validation (CV) based on subjects, and for each fold we have 60\%/20\%/20\% for pre-training/fine-tuning/testing. Within the fine-tuning data, 20\% is used for validation. For PAMAP2, we use 4-fold CV based on subjects, and for each fold 5/1/1/2 subjects' data are used for pre-training/fine-tuning/validation/testing respectively.

\begin{table}
\centering
\setlength{\tabcolsep}{0.15mm}
\begin{tabular}{ccccccc}
\toprule
Dataset   & Freq. & Seq. &  Overlap & \# & Signals  & \# \\
   & (Hz) & length & (\%) & Samples & & Classes \\ \midrule
SleepEDFx & 100         & 3000   & 0     & 195334       & \makecell{EEG (2), \\ EOG (1)}               & 5       \\
UCI-HAR   & 50          & 128      & 50      & 10299        & \makecell{Acc (3), \\ Ang vel (3)} & 6       \\
PAMAP2    & 100         & 256    & 50       & 10427        & \makecell{Acc (9), \\ Ang vel (9)} & 9  \\ \bottomrule 
\end{tabular}
\caption{Dataset settings for the main experiments and ablation studies (except Table~\ref{tab:3-sensor}). The numbers in brackets in Column "Signals" represent the number of channels. "Acc" is acceleration, "Ang vel" is angular velocity. }
\label{tab:dataset_setting}
\end{table}

\subsubsection{Implementation Details}

We use $10$ epochs for both pre-training and fine-tuning and use $4$/$1$/$1$ warm-up epochs for SleepEDFx/PAMAP2/UCI-HAR, respectively. For prior GMMs, the number of random training pairs $N_{\mathrm{pair}} = 4000$ with segment length $4$, and the GMMs are fitted with maximum $200$ iterations. All models used for comparison are re-implemented with the same encoder structure to eliminate the effect of varying encoder capacities. 
Other implementation details are presented in Supp. Sec.~\ref{sec:implement_details} and sensitivity tests on warm-up epochs and GMM-related hyperparameters are listed in Supp. Sec.~\ref{sec:hyper_sens}. The network structures of encoders, Transformers, and projectors are listed in Supp. Sec.~\ref{sec:network_structure}. 

We use two metrics averaged over classes suitable for imbalanced datasets: balanced classification accuracy ($\mathrm{Acc} = \frac{1}{2}(\frac{\mathrm{TP}}{\mathrm{TP}+\mathrm{FN}}+\frac{\mathrm{TN}}{\mathrm{TN}+\mathrm{FP}})$) and macro F1 score ($\mathrm{MF1} = \frac{2\mathrm{TP}}{2\mathrm{TP}+\mathrm{FP}+\mathrm{FN}} $). All experiments are performed using three random seeds. The mean and standard deviations of the cross-validation results of the three seeds are reported.

\subsection{Comparison with Other Approaches}

\begin{table*}[!t]
\centering
\setlength{\tabcolsep}{1mm}
\begin{tabular}{ccccccc}
\toprule
      & \multicolumn{2}{c}{SleepEDFx}           & \multicolumn{2}{c}{UCI-HAR}             & \multicolumn{2}{c}{PAMAP2}              \\
Method       & Acc(\%)               & MF1(\%)                 & Acc(\%)               & MF1(\%)                 & Acc(\%)               & MF1(\%)                 \\ \midrule
\textit{Fully Supervised} &
  \textit{73.06 $\pm$ 1.14} &
  \textit{73.76 $\pm$ 1.16} &
  \textit{89.71 $\pm$ 0.63} &
  \textit{89.68 $\pm$ 0.76} &
  \textit{76.93 $\pm$ 1.69} &
  \textit{72.88 $\pm$ 1.93} \\
\textit{Supervised FN Attraction} &
  \textit{69.95 $\pm$ 0.75} &
  \textit{71.25 $\pm$ 1.01} &
  \textit{88.94 $\pm$ 0.60} &
  \textit{88.94 $\pm$ 0.64} &
  \textit{64.15 $\pm$ 5.29} &
  \textit{59.04 $\pm$ 6.71} \\ \midrule
FOCAL~\cite{liu_focal_2023}      & 63.34 $\pm$ 0.87       & 63.80 $\pm$ 0.74       & 83.52 $\pm$ 2.26       & 83.10 $\pm$ 2.97       & 56.05 $\pm$ 8.72       & 49.33 $\pm$ 9.53       \\
CroSSL~\cite{deldari_crossl_2024}       & 68.17 $\pm$ 0.98       & 68.41 $\pm$ 1.28       & 88.22 $\pm$ 0.85       & 88.08 $\pm$ 0.83       & 59.92 $\pm$ 5.09       & 52.69 $\pm$ 6.73       \\ 
TS-GAC~\cite{wang_graph_2024}     & 61.38 $\pm$ 1.92       & 60.92 $\pm$ 2.42       & 85.27 $\pm$ 0.43       & 84.94 $\pm$ 0.38       & \ul{64.31 $\pm$ 4.02} & 57.41 $\pm$ 5.96 \\ \midrule
SimCLR~\cite{chen_simple_2020}     & 67.35 $\pm$ 1.34       & 67.27 $\pm$ 2.48       & 87.52 $\pm$ 1.84       & 87.31 $\pm$ 1.94       & 57.80 $\pm$ 6.76       & 50.59 $\pm$ 7.29       \\
TS2Vec~\cite{yue_ts2vec_2022}       & 69.69 $\pm$ 0.23       & 69.58 $\pm$ 0.38       & 86.01 $\pm$ 1.58       & 85.74 $\pm$ 1.78       & 60.64 $\pm$ 5.44       & 54.33 $\pm$ 6.88       \\
InfoTS~\cite{luo_time_2023}      & \ul{70.11 $\pm$ 0.25} & 67.83 $\pm$ 0.93       & 85.96 $\pm$ 0.72       & 85.63 $\pm$ 0.54       & 58.93 $\pm$ 7.47       & 52.64 $\pm$ 8.49       \\
TFCC~\cite{wu_multi-view_2024}       & 66.41 $\pm$ 1.90       & 67.43 $\pm$ 1.48       & 86.39 $\pm$ 1.27       & 86.22 $\pm$ 1.23       & 58.79 $\pm$ 6.50       & 52.16 $\pm$ 7.04       \\ \midrule
Baseline Model    & 68.06 $\pm$   2.03     & 69.41 $\pm$   1.10     & 87.77 $\pm$   0.68     & 87.50 $\pm$   0.74     & 59.52 $\pm$   3.43     & 52.72 $\pm$   4.61     \\ \midrule
DCL~\cite{chuang_debiased_2020}    & 68.55 $\pm$ 0.13       & \ul{69.82 $\pm$ 0.21} & 88.40 $\pm$ 0.97       & 88.26 $\pm$ 1.23       & 63.11 $\pm$ 6.05 & 57.37 $\pm$ 7.65 \\
FN Cancel~\cite{huynh_boosting_2022}   & 66.85 $\pm$ 0.85       & 68.21 $\pm$ 1.10       & 87.14 $\pm$ 0.94       & 86.98 $\pm$ 1.16       & 61.48 $\pm$ 6.14       & 55.69 $\pm$ 8.31       \\
FN Attract~\cite{huynh_boosting_2022}  & 64.44 $\pm$ 0.91       & 65.86 $\pm$ 1.50       & 84.53 $\pm$ 2.36       & 84.16 $\pm$ 2.57       & 62.63 $\pm$ 7.84       & 56.19 $\pm$ 9.82       \\
IFND~\cite{chen_incremental_2022}        & 68.24 $\pm$ 0.36       & 69.31 $\pm$ 0.35       & 86.41 $\pm$ 1.46       & 86.13 $\pm$ 1.50       & 62.84 $\pm$ 4.32       & 54.99 $\pm$ 5.75       \\
SoftCLT~\cite{lee_soft_2024}       & 51.98 $\pm$ 3.17       & 50.02 $\pm$ 3.28       & 83.51 $\pm$ 2.08       & 83.09 $\pm$ 2.18       & 56.91 $\pm$ 6.31       & 50.18 $\pm$ 6.42       \\
StatioCL-ADF~\cite{wu_statiocl_2024} & 67.60 $\pm$ 0.83       & 68.58 $\pm$ 1.00       & \ul{88.49 $\pm$ 1.30} & \ul{88.31 $\pm$ 1.45} & 59.50 $\pm$ 4.33       & 52.34 $\pm$ 5.63       \\
GloFND~\cite{balmaseda_discovering_2025}       & 67.07 $\pm$ 1.77       & 68.35 $\pm$ 1.35       & 86.60 $\pm$ 0.71       & 86.41 $\pm$ 0.65       & 62.91 $\pm$ 6.52       & 56.99 $\pm$ 8.97       \\
SmdCLR~\cite{jin_time_2025} & 67.31 $\pm$ 2.61 & 67.11 $\pm$ 2.38 & 85.67 $\pm$ 1.54 & 85.12 $\pm$ 1.34 & 61.78 $\pm$ 3.78 & 54.36 $\pm$ 5.81 \\
Li \textit{et al.}~\cite{li_negative_2026}  & 67.98 $\pm$ 0.71 & 69.79 $\pm$ 0.57 & 88.22 $\pm$ 0.79 & 88.16 $\pm$ 0.74 & 64.11 $\pm$ 3.83 & \ul{59.25 $\pm$ 5.62} \\\midrule
FAIRER (Ours) &
  \textbf{71.92 $\pm$ 0.35} &
  \textbf{71.41 $\pm$ 0.37} &
  \textbf{89.80 $\pm$ 1.18} &
  \textbf{89.71 $\pm$ 1.41} &
  \textbf{67.43 $\pm$ 5.56} &
  \textbf{61.57 $\pm$ 6.72} \\ \bottomrule
\end{tabular}%
\caption{Comparison with supervised methods, baseline model, and state-of-the-art methods. The best and second-best results are highlighted in \textbf{bold} and \ul{underlined}, respectively, excluding the two supervised methods. }
\label{tab:sota}
\end{table*}

We used the following five types of methods to compare with our method where SSL means self-supervised learning:

\ul{Supervised Methods}: The fully supervised model trains the encoders, Transformers, and classifier on all training data with ground-truth labels, serving as a supervised reference. 
Supervised false negative attraction uses ground-truth labels to reclassify same-label negative pairs as positive pairs in all contrastive learning modules, providing a reference for false negative attraction with label information.

\ul{Multi-sensor time series SSL}: FOCAL~\cite{liu_focal_2023}, CroSSL~\cite{deldari_crossl_2024}, TS-GAC~\cite{wang_graph_2024}.

\ul{Classic time series SSL}: SimCLR~\cite{chen_simple_2020}, TS2Vec~\cite{yue_ts2vec_2022}, InfoTS~\cite{luo_time_2023}, TFCC~\cite{wu_multi-view_2024}. These methods accept single-sensor inputs, so multi-sensor data are stacked across channels.

\ul{Baseline Model}: The baseline model has the contrastive backbone without the false negative handling approach.

\ul{False negative handling methods}: DCL~\cite{chuang_debiased_2020}, FN with cancellation or attraction~\cite{huynh_boosting_2022}, IFND~\cite{chen_incremental_2022},  SoftCLT~\cite{lee_soft_2024}, StatioCL~\cite{wu_statiocl_2024}, and GloFND~\cite{balmaseda_discovering_2025}, SmdCLR~\cite{jin_time_2025}, and Li \textit{et al.}~\cite{li_negative_2026}. We adapt only StatioCL's ADF-based prior, as its temporal-specific false-negative design is not directly compatible with our backbone. Only the self-supervised part of SmDCLR is adapted for comparison. IFND and Li \textit{et al.} are reimplemented following the original paper. For a fair comparison, all false-negative handling methods are plugged into the same baseline model.

The results are reported in Table~\ref{tab:sota}. FAIRER consistently outperforms the baseline model in both Acc and MF1 across all three datasets, demonstrating the effectiveness of the proposed false-negative handling strategy. FAIRER also has the best Acc and MF1 among all self-supervised learning approaches across all three datasets. 
Interestingly, FAIRER outperforms the supervised false-negative attraction method on all three datasets, and even gets comparable results with the fully supervised model on UCI-HAR. One possible explanation is that class labels provide only coarse sample-level supervision, so treating all same-class pairs as positives may not be equally suitable across all contrastive learning objectives. In contrast, FAIRER adopts a more selective strategy that attracts and weights candidate pairs only when both representation- and signal-level evidence agree.

We also compare the time needed for computing priors with the methods using precomputed priors (StatioCL~\cite{wu_statiocl_2024} and SoftCLT~\cite{lee_soft_2024}). Table~\ref{tab:prior_time} shows that our method is more efficient in prior computation. This advantage arises because FAIRER fits one-dimensional GMMs using a fixed number of prior pairs, whereas ADF- and DTW-based priors require more costly signal-level operations or comparisons across the entire dataset. 
We also computed the overhead needed for binary classifier training and false-negative filtering in Supp. Sec.~\ref{sec:time_analysis}.

\begin{table}
\centering
\setlength{\tabcolsep}{2mm}
\begin{tabular}{cccc}
\toprule
Method       & SleepEDFx       & UCI-HAR    & PAMAP2     \\ \midrule
StatioCL-ADF & 8 h 37 m 45 s & 8 m 23 s & 44 m     \\
SoftCLT      & 49 m 13 s     & 8 m 33 s & 32 m 2 s \\
Ours         & \textbf{18 s}            & \textbf{0.196 s}    & \textbf{0.013 s}  \\ \bottomrule
\end{tabular}%
\caption{Prior computation time. The reported time is averaged over all folds using the same random seed.}
\label{tab:prior_time}
\end{table}

\subsection{Ablation Studies}

\begin{table*}
\centering
\begin{tabular}{ccccccc}
\toprule
Method           & \multicolumn{2}{c}{SleepEDFx}           & \multicolumn{2}{c}{UCI-HAR}      & \multicolumn{2}{c}{PAMAP2}              \\
                 & Acc(\%)            &MF1(\%)             & Acc(\%)            &MF1(\%)             & Acc(\%)            &MF1(\%)             \\ \midrule
Full  model & \textbf{71.92 ± 0.35} & \textbf{71.41 ± 0.37} & \textbf{89.80 ± 1.18} & \textbf{89.71 ± 1.41} & \textbf{67.43 ± 5.56} & \textbf{61.57 ± 6.72} \\
Without inter-sensor & 69.75 ± 0.59       & 70.73 ± 0.53       & 87.50 ± 0.71       & 87.39 ± 0.75       & \ul{65.17 ± 5.12} & 58.61 ± 7.64       \\
Without temporal     & 70.69 ± 0.48       & \ul{70.87 ± 0.54} & \ul{88.49 ± 0.96} & \ul{88.30 ± 1.05} & 63.70 ± 6.21       & 56.87 ± 7.11       \\
Without intra-sensor & \ul{70.79 ± 0.08} & 70.75 ± 0.47       & 87.86 ± 0.89       & 87.78 ± 0.85       & 64.81 ± 5.25       & \ul{59.98 ± 6.26} \\\bottomrule
\end{tabular}
\caption{Ablation study on false-negative handling in different contrastive learning (CL) modules.}
\label{tab:ablation_module}
\end{table*}

\begin{table*}
\centering
\begin{tabular}{ccccccc}
\toprule
Method    & \multicolumn{2}{c}{SleepEDFx} & \multicolumn{2}{c}{UCI-HAR} & \multicolumn{2}{c}{PAMAP2}  \\
          & Acc(\%)       &MF1(\%)        & Acc(\%)          &MF1(\%)          & Acc(\%)      &MF1(\%)       \\ \midrule
Full model & \textbf{71.92 ± 0.35} & \textbf{71.41 ± 0.37} & \textbf{89.80 ± 1.18} & \textbf{89.71 ± 1.41} & \textbf{67.43 ± 5.56} & \textbf{61.57 ± 6.72} \\
Without binary classifiers & \ul{70.63 ± 0.55}    & \ul{71.17 ± 0.89}    & \ul{88.00 ± 1.09}    & \ul{87.87 ± 1.18}    & \ul{66.94 ± 4.78}    & \ul{60.57 ± 6.72}    \\
Without prior model & 69.81 ± 0.38  & 70.07 ± 0.99  & 86.87 ± 0.66     & 86.71 ± 0.74    & 57.08 ± 6.38 & 50.89 ± 8.40 \\ \bottomrule
\end{tabular}
\caption{Ablation study on prior GMMs and binary classifiers.}
\label{tab:ablation_binary_prior}
\end{table*}

\begin{table}[t]
\centering
\setlength{\tabcolsep}{0.8mm}
\begin{tabular}{cccccccc}
\toprule
         &          & \multicolumn{2}{c}{SleepEDFx} & \multicolumn{2}{c}{UCI-HAR}   & \multicolumn{2}{c}{PAMAP2}    \\ 
Module   & Method   & P             & FAR $\downarrow$         & P             & FAR $\downarrow$         & P             & FAR $\downarrow$        \\ \midrule
         & Binary   & \textbf{31.0} & 59.4          & 32.3          & 39.9          & 26.0          & 32.4          \\
Inter    & Prior    & 27.1          & 86.8          & 28.7          & 41.7          & 25.7          & 27.5          \\
         & Ours & 30.4          & \textbf{53.1} & \textbf{38.8} & \textbf{21.3} & \textbf{30.2} & \textbf{14.9} \\ \midrule
         & Binary   & \textbf{27.3} & 60.3          & 25.4          & 39.5          & 26.6          & 26.0          \\
Intra    & Prior    & 27.1          & 86.8          & 28.7          & 41.7          & 25.7          & 27.5          \\
         & Ours & 27.1          & \textbf{52.2} & \textbf{30.1} & \textbf{27.0} & \textbf{31.3} & \textbf{14.3} \\ \midrule
         & Binary   & 27.0          & 72.4          & 24.9          & 44.8          & 24.6          & 34.7          \\
Temporal & Prior    & \textbf{27.3} & 74.0          & 23.1          & 49.3          & 23.0          & 26.3          \\
         & Ours & 27.0          & \textbf{53.8} & \textbf{27.9} & \textbf{30.0} & \textbf{30.2} & \textbf{13.6} \\\bottomrule
\end{tabular}%
\caption{Precision (P) and false attraction rate (FAR) of using binary classifier, prior model, and the combination of both. The results are averaged over folds using one seed.}
\label{tab:analysis}
\end{table}

\begin{table}
\centering
\setlength{\tabcolsep}{0.4mm}
\begin{tabular}{@{}ccccc@{}}
\toprule
         & \multicolumn{2}{c}{SleepEDFx   Telemetry} & \multicolumn{2}{c}{PAMAP2-3} \\
  & Acc(\%)             & MF1(\%)              & Acc(\%)          & MF1(\%)           \\ \midrule
Base & 68.57 $\pm$   2.47      & 67.04 $\pm$   3.20      & 61.90 $\pm$   6.11   & 55.14 $\pm$   6.46   \\
Ours & \textbf{71.94 $\pm$   2.71} & \textbf{70.40 $\pm$   2.29} & \textbf{64.76 $\pm$   6.00} & \textbf{59.12 $\pm$   5.72} \\ \bottomrule
\end{tabular}%
\caption{Performances on three-sensor datasets. "Base" is the baseline model.}
\label{tab:3-sensor}
\end{table}

\subsubsection{Ablation on Contrastive Modules}

To assess FAIRER’s effectiveness across the contrastive learning modules, we conduct the ablation study reported in Table~\ref{tab:ablation_module}. Although the impact of removing false-negative handling from each contrastive module varies across datasets, the complete model with false-negative handling in all contrastive learning modules achieves the best results on all datasets, showing the complementary effect of all modules.

\subsubsection{Ablation on Binary Classifiers and Prior GMMs}

To examine the complementary effects of the two false-negative selection components, we separately ablate the binary classifiers and prior GMMs, with the results reported in Table~\ref{tab:ablation_binary_prior}. Adding the prior GMMs improves performance on all three datasets, especially on PAMAP2. In contrast, using only the binary classifiers brings limited improvement on SleepEDFx and even degrades performance on UCI-HAR and PAMAP2, suggesting that representation-based false-negative selection is less effective when used independently. Combining the binary classifiers with the prior GMMs achieves the best performance on all datasets, supporting the complementary roles of representation-level evidence and signal-level evidence in false-negative selection.

\subsection{Analysis on the Effects of Binary Classifiers and Prior GMMs}

To better understand how the binary classifiers, prior GMMs, and their combination perform during false-negative selection, we analyse their ability to identify false negatives across different contrastive learning modules using training data labels as a reference for pairwise relatedness (Table~\ref{tab:analysis}). 
Two metrics are used, Precision (P), the percentage of same-class pairs among all attracted pairs, and False attraction rate (FAR), the percentage of attracted different-class pairs among all different-class pairs. FAR is critical because false attraction introduces incorrect positive supervision and is potentially harmful to representation learning.

Across all three contrastive modules and datasets, the agreement strategy consistently lowers FAR compared with using either branch alone, while maintaining competitive or better precision. 
This suggests that the agreement rule helps filter out high-risk candidates that would be selected by only one branch.
The effect is especially clear on PAMAP2, where FAIRER reduces FAR in all three modules while improving precision, consistent with the large degradation caused by removing the prior branch in Table~\ref{tab:ablation_binary_prior}. 
These results support the central design of FAIRER: false-negative attraction should prioritize suppressing erroneous attraction of true negatives rather than maximizing the number of mined false negatives.

In order to show that such improvement does not come from solely attracting less samples, we also calculate precision and FAR when selecting the same number of samples with only binary classifiers, only GMM priors, and the consensus between the two branches (See Supp. Sec.~\ref{sec:same_sample_analysis}). Under this scenario, using agreement rule generally achieves the highest precision and lowest FAR across datasets.

\subsection{Additional Experiments with 3-sensor Datasets}

We demonstrate that FAIRER can be extended beyond two-sensor inputs by conducting experiments with two three-sensor datasets, SleepEDFx-Telemetry~\cite{kemp_analysis_2000, goldberger_physiobank_2000} with EOG, EMG, and EEG signals and PAMAP2-3~\cite{reiss_IntroducingAN_2012} with acceleration, angular velocity, and magnetometer data (see Supp. Sec.~\ref{sec:datasets} for more details). 
They use the same CV setup as aforementioned SleepEDFx and PAMAP2. 

Table~\ref{tab:3-sensor} reports the results. FAIRER improves both Acc and MF1 over the baseline model on both datasets. These results provide evidence that the proposed false-negative attraction strategy is not restricted to two-sensor configurations and remains applicable when three-sensor inputs are used.

\section{Conclusion}

We introduce FAIRER, a unified framework for addressing false-negative problem in temporal, intra-sensor, and inter-sensor contrastive learning for multi-sensor time series data. FAIRER combines representation-level binary classifier predictions with raw-signal prior GMM estimates to identify false negatives while reducing erroneous attraction of true negatives. Experimental results show that FAIRER outperforms current false-negative handling approaches in downstream classification tasks, and analysis shows that the agreement rule reduces the false attraction rate. One limitation is that conservative agreement may miss ambiguous false negatives that are mixed with hard negatives without ground-truth labels, and we leave it for future work.

\section{Acknowledgement}

Computational resources were provided by the National Academic Infrastructure for Supercomputing in Sweden (NAISS), funded by the Swedish Research Council.

\bibliography{references}

\clearpage
\appendix
\section{Appendix}

\setcounter{secnumdepth}{2}

\section{Experiment setup}

\subsection{Datasets}
\label{sec:datasets}

For the main results with 2-sensor inputs, we use the three datasets below:

\ul{SleepEDFx}~\cite{kemp_analysis_2000, goldberger_physiobank_2000}: We use the Sleep Cassette subset, which contains 153 sleep recordings from 82 subjects. We use 5-fold cross-validation (CV) based on subjects, and for each fold we have 60\%/20\%/20\% for pre-training/fine-tuning/testing. Within the fine-tuning data, 20\% is used for validation. Following COCOA~\cite{deldari_cocoa_2022}, we also merge N3 and N4 stages into a single class and removed the unscored and movement segments, so that SleepEDFx contain five sleep stages used for classification: Awake, Rapid Eye Movement, N1, N2-N3, and N4.

\ul{UCI-HAR}~\cite{anguita_APD_2013}: UCI-HAR dataset contains smartphone sensor data of 6 different activities collected from 30 subjects with age range 19-48 years. We also use 5-fold CV based on subjects, with the same subject-aware split as SleepEDFx. It contains six classes: walking, walking upstairs, walking downstairs, sitting, standing, laying.

\ul{PAMAP2}~\cite{reiss_IntroducingAN_2012}: PAMAP2 dataset contains data of 18 different physical activities performed by 9 subjects wearing 3 inertial measurement units (IMU) and a heart rate monitor. We take 9-channel acceleration and gyroscope data, each created by concatenating 3D acceleration or gyroscope readings from 3 IMUs. Following the class definition in COCOA~\cite{deldari_cocoa_2022}, we use 9 of the 18 classes for classification: sitting, standing, walking, running, cycling, nordic-walking, ascending stairs, descending stairs, rope jumping. We use 4-fold CV based on subjects, in which subject 109 is only used for pre-training since it has only one class of data and a much smaller data volume. For each fold, 5 subjects' data are used for pre-training, 1 subject's data is used for fine-tuning, 1 subject's data is used for validation during fine-tuning, and 2 subjects' data are used for testing. 

For the experiments on three-sensor datasets, we use the following two datasets:

\ul{SleepEDFx-Telemetry}~\cite{kemp_analysis_2000, goldberger_physiobank_2000}: We use the Sleep Telemetry subset from SleepEDFx dataset, which contains 44 sleep recordings from 22 subjects. It contains EOG, EMG and EEG signals sampled at 100 Hz. We use the same 5-fold validation setup and class definition as the aforementioned SleepEDFx.

\ul{PAMAP2-3}~\cite{reiss_IntroducingAN_2012}: In addition to aforementioned acceleration and angular velocity data, we also include magnetic-field measurements from the magnetometer. The magnetometer data from all 3 IMUs are stacked and preprocessed the same way as the other two sensor data. We also use the same class definitions and 4-fold validation splitting as the aforementioned PAMAP2.

\subsection{Implementation Details}
\label{sec:implement_details}

The batch size is $128$, the learning rate is $1e-3$, and the optimiser is AdamW with weight decay $3e-4$ and betas $(0.5, 0.99)$ for the training of both the contrastive backbone and the binary classifiers. For pre-training loss, we take $0.1$, $0.6$, and $0.4$ for $\lambda_1$, $\lambda_2$, and $\lambda_3$, respectively. For augmentations, the scale ratio, jitter ratio, and mask dropping ratio are set to $1.5$, $2$, and $0.2$ respectively. The temperature $\tau$ for contrastive learning is fixed to $0.2$. For prediction horizon in temporal contrastive module, $L=50, 5, 3$ for SleepEDFx, PAMAP2, and UCI-HAR, respectively. The three seeds used for the main experiments are $0,20,\mathrm{and\ } 40$.

The experiments are conducted on Rocky Linux 8 using one NVIDIA A40 GPU with 48GB memory and an Intel Xeon Gold 6338 CPU at 2.0 GHz. We implemented the method in Python 3 using PyTorch 2.1.2, NumPy 1.25.1, SciPy 1.11.1, and scikit-learn 1.4.2.

\subsection{Network Structures}
\label{sec:network_structure}

The detailed network structures of encoders, Transformers, and projectors are shown in Table~\ref{tab:network_architecture}. The encoder is a 3-layer convolution neural network, and the Transformer is of depth 4. The intra-sensor and inter-sensor projectors share the same network structure, which is a 2-layer multi-layer perceptron (MLP), but they have separate weights. 

\begin{table*}
\centering
\setlength{\tabcolsep}{3mm}
\begin{tabular}{cp{13cm}c}
\toprule
Component & Architecture & Output \\
\midrule
Encoder
& Three Conv1D blocks with channels
$C_m\!\rightarrow\!32\!\rightarrow\!64\!\rightarrow\!128$,
kernels $(25,8,8)$, strides $(3,1,1)$, and paddings $(12,4,4)$ where $C_m$ denotes the number of input channels for sensor $m$. We denote $L_m$ as the encoder output sequence length for sensor $m$.
& $128L_m$\\
\midrule
Transformer
& Linear embedding $128\!\rightarrow\!64$ followed by four Transformer blocks.
Each block uses four-head self-attention and an feed-forward network with hidden dimension 64.
& 64 \\
\midrule
Projector
& Two-layer MLP projection heads with dimensions
$64\!\rightarrow\!64\!\rightarrow\!32$.
& 32 \\
\midrule
Classifier
& Two-layer MLP with dimensions
$64M\!\rightarrow\!64\!\rightarrow\!K$,
where $M$ is the number of sensors and $K$ is the number of classes.
& $K$ \\
\bottomrule
\end{tabular}
\caption{Network architecture summary.}
\label{tab:network_architecture}
\end{table*}

\section{Significance Tests}

\begin{table}
\centering
\begin{tabular}{ccccc}
\toprule
Dataset                     & Setup    & \#seeds & $p_\mathrm{Acc}$     & $p_\mathrm{MF1}$    \\ \midrule
PAMAP2                      & 2-sensor & 3       & 0.065          & 0.066          \\
SleepEDFx                   & 2-sensor & 3       & \textbf{0.047} & \textbf{0.040} \\
UCI-HAR                     & 2-sensor & 3       & \textbf{0.047} & \textbf{0.036} \\
PAMAP2-3          & 3-sensor & 3       & 0.136          & 0.062          \\
SleepEDFx-T  & 3-sensor & 3       & \textbf{0.035} & 0.087          \\ \midrule
PAMAP2              & 2-sensor & 10      & \textbf{0.013} & \textbf{0.048} \\
PAMAP2-3           & 3-sensor & 10      & \textbf{0.013} & \textbf{0.021} \\
SleepEDFx-T & 3-sensor & 10      & \textbf{0.036} & \textbf{0.015} \\ \bottomrule
\end{tabular}
\caption{Paired $t$-test results on the comparisons between FAIRER and Baseline Model. "SleepEDFx-T" is for SleepEDFx-Telemetry. \textbf{Bold} numbers are significant results ($p<0.05$).}
\label{tab:significance}
\end{table}

\begin{table}
\setlength{\tabcolsep}{1.6mm}
\begin{tabular}{cccc}
\toprule
\multicolumn{2}{c}{10-seed Results} & Baseline     & Ours                  \\ \midrule
PAMAP2                 & Acc (\%)   & 61.78 ± 6.94 & \textbf{64.49 ± 5.55} \\
                       & MF1 (\%)   & 56.60 ± 8.94 & \textbf{58.83 ± 7.50} \\
SleepEDFx-T    & Acc (\%)   & 67.48 ± 3.83 & \textbf{69.54 ± 2.66} \\
                       & MF1 (\%)   & 65.97 ± 3.96 & \textbf{68.57 ± 2.48} \\
PAMAP2-3               & Acc (\%)   & 61.31 ± 6.32 & \textbf{62.96 ± 6.74} \\
                       & MF1 (\%)   & 55.09 ± 7.56 & \textbf{56.85 ± 7.91} \\ \bottomrule
\end{tabular}
\caption{10-seed performances.}
\label{tab:res_10seed}
\end{table}

Table~\ref{tab:significance} reports the paired $t$-test results for Acc and MF1 between FAIRER and Baseline Model where experiments with different seeds are regarded as independent trials. With three seeds, FAIRER achieves statistically significant improvements on SleepEDFx and UCI-HAR in the two-sensor setting, while the results on PAMAP2 and the three-sensor datasets are less conclusive. Since PAMAP2 and the three-sensor settings show larger performance variance across runs, we further increase the number of seeds to 10 to obtain a more reliable significance assessment. Tab.~\ref{tab:res_10seed} reports the 10-seed performances on PAMAP2 and the three-sensor datasets. With 10 seeds, the improvements become statistically significant for both Acc and MF1 on PAMAP2 and the 3-sensor datasets, indicating that the performance gains are consistent across more independent runs.

\section{Additional Experiments}

\subsection{Computation Time}
\label{sec:time_analysis}

\begin{table}
\centering
\setlength{\tabcolsep}{1mm}
\begin{tabular}{cccccc}
\toprule
        & Binary & FN     & Binary & FN   & S-H \\
        & time  & time      & \% & \%   & ratio \\ \midrule
PAMAP2  & 0.62 & 1.09 & 13.58 & 24.02 & 1.00x             \\
UCI-HAR & 0.54  & 0.43  & 13.7   & 10.74  & 0.59x             \\
SleepEDFx & 63.13  & 177.91  & 17.26 & 48.63 & 187.35x \\ \bottomrule
\end{tabular}%
\caption{Per-epoch computational overhead of binary classifier training and false negative (FN) filtering. "Binary time" and "FN time" report mean time in seconds across folds. "Binary \%" and "FN \%" denote the percentage increase relative to training time without binary classifier training and FN filtering. "S-H ratio" is computed as the product of the number of samples and the temporal prediction horizon, with the PAMAP2 value used as the normalization reference.}
\label{tab:overhead_time}
\end{table}

We compute the time overhead for training binary classifiers and false negative filtering, averaged across folds using the same seed.
Table~\ref{tab:overhead_time} shows that binary classifier training adds a relatively stable overhead across datasets, while FN filtering varies more strongly from UCI-HAR to SleepEDFx. This overhead time variation broadly reflect the fact that datasets with more samples and longer temporal prediction horizons require more filtering operations.

\subsection{Analysis on the Effects of the Agreement Rule}
\label{sec:same_sample_analysis}

\begin{table}
\centering
\begin{tabular}{lccc}
\hline
Dataset & Method & Precision & FAR \\
\hline
SleepEDFx & Binary & 27.38 $\pm$0.09 & 53.86 $\pm$ 4.70 \\
 & Prior & 27.39 $\pm$ 0.11 & 53.85 $\pm$ 4.69 \\
 & Ours & \textbf{27.40 $\pm$ 0.09} & \textbf{53.84 $\pm$ 4.71} \\
UCI-HAR & Binary & 24.03 $\pm$ 0.58 & 34.33 $\pm$ 0.05 \\
 & Prior & 25.87 $\pm$ 0.49 & 33.52 $\pm$ 0.42 \\
 & Ours & \textbf{27.59 $\pm$ 0.31} & \textbf{32.74 $\pm$ 0.30} \\
PAMAP2 & Binary & 25.62 $\pm$ 0.94 & 16.03 $\pm$ 1.19 \\
& Prior & 21.78 $\pm$ 0.26 & 16.91 $\pm$ 1.09 \\
 & Ours & \textbf{28.24 $\pm$ 0.32} & \textbf{15.50 $\pm$ 1.04} \\
\hline
\end{tabular}
\caption{Precision and FAR when selecting the same number of false negative candidates in Binary, Prior, or the agreement branch.}
\label{tab:same_number_analysis}
\end{table}

In order to show that the performance improvement is not purely from selecting fewer samples for attraction, we take the number of pairs selected after the agreement rule $K$, and uniformly sample $K$ pairs from the binary classifier candidates and prior model candidates, and compare their precision and FAR. As Tab.~\ref{tab:same_number_analysis} shows, using agreement rule achieves the highest precision and lowest FAR across datasets.

\subsection{Ablation Studies}

\subsubsection{Ablation on Choice of Prior}

To justify combining log-RMS energy with the transition feature $\delta$, we compare four prior configurations: log-RMS alone, $\delta$ alone, bivariate GMMs fitted to their separate similarity scores, and univariate GMMs fitted to the similarity computed from their concatenated representations. As shown in Table~\ref{tab:ablation_prior}, the log-RMS prior improves over the baseline while the transition prior is less effective, suggesting that amplitude-related information is more informative than temporal variation alone for identifying potential false negatives. Using Bivariate GMMs shows no improvement over using only the log-RMS prior, suggesting that such joint formulation does not effectively exploit their complementary information. Directly concatenating them gives the best overall results across the three datasets, supporting the benefit of combining log-RMS and transition information for false negative selection.

\begin{table*}
\centering
\begin{tabular}{@{}ccccccccc@{}}
\toprule
\multicolumn{3}{c}{Prior}          & \multicolumn{2}{c}{SleepEDFx}              & \multicolumn{2}{c}{UCI-HAR}       & \multicolumn{2}{c}{PAMAP2}              \\
log-RMS     & $\delta$     &  Usage  & Acc(\%)               & MF1(\%)                   & Acc(\%)               & MF1(\%)                 & Acc(\%)               & MF1(\%)                 \\ \midrule
\checkmark &            &          & \ul{70.35 $\pm$ 0.85} & \textbf{71.42 $\pm$ 0.51} & \ul{87.82 $\pm$ 1.09} & \ul{87.68 $\pm$ 1.12} & \ul{64.37 $\pm$ 6.33} & 57.64 $\pm$ 8.22       \\
           & \checkmark &          & 69.04 $\pm$ 1.48       & 70.55 $\pm$ 1.16          & 85.82 $\pm$ 2.75       & 85.27 $\pm$ 3.41       & 61.56 $\pm$ 4.50       & 54.39 $\pm$ 6.88       \\
\checkmark & \checkmark & Separate & 69.61 $\pm$ 0.89       & 70.40 $\pm$ 0.87          & 87.08 $\pm$ 2.11       & 86.66 $\pm$ 2.50       & 63.75 $\pm$ 7.12       & \ul{58.07 $\pm$ 7.61} \\
\checkmark &
  \checkmark &
  Concat &
  \textbf{71.92 $\pm$ 0.35} &
  \ul{71.41 $\pm$ 0.37} &
  \textbf{89.80 $\pm$ 1.18} &
  \textbf{89.71 $\pm$ 1.41} &
  \textbf{67.43 $\pm$ 5.56} &
  \textbf{61.57 $\pm$ 6.72} \\\bottomrule
\end{tabular}%
\caption{Ablation study on different prior configurations.}
\label{tab:ablation_prior}
\end{table*}

\subsubsection{Ablation Study on Prior Mixture Model}

Table~\ref{tab:ablation_gmm} compares different mixture models, Bayesian mixture model (BMM) and Gaussian mixture model (GMM), for estimating the prior-based false negative probability. GMM consistently outperforms BMM across all three datasets in both Acc and MF1 especially on UCI-HAR and PAMAP2. Therefore, we use GMM in our method.

\begin{table*}
\centering
\begin{tabular}{@{}ccccccc@{}}
\toprule
                    & \multicolumn{2}{c}{SleepEDFx} & \multicolumn{2}{c}{UCI-HAR} & \multicolumn{2}{c}{PAMAP2}   \\
Prior mixture model & Acc(\%)        &MF1(\%)         & Acc(\%)       &MF1(\%)        & Acc(\%)       &MF1(\%)         \\ \midrule
GMM & \textbf{71.92 $\pm$ 0.35} & \textbf{71.41 $\pm$ 0.37} & \textbf{89.80 $\pm$ 1.18} & \textbf{89.71 $\pm$ 1.41} & \textbf{67.43 $\pm$ 5.56} & \textbf{61.57 $\pm$ 6.72} \\
BMM                 & 70.67 $\pm$ 0.44  & 71.18 $\pm$ 0.14  & 86.87 $\pm$ 0.66 & 86.71 $\pm$ 0.74 & 64.90 $\pm$ 9.82 & 58.87 $\pm$ 10.51 \\ \bottomrule
\end{tabular}%
\caption{Ablation study on the choice of prior mixture model.}
\label{tab:ablation_gmm}
\end{table*}

\subsection{Hyperparameter Sensitivity Tests}
\label{sec:hyper_sens}

\begin{table*}
\centering
\begin{tabular}{@{}ccccccc@{}}
\toprule
Warm-up & \multicolumn{2}{c}{SleepEDFx}                 & \multicolumn{2}{c}{UCI-HAR}             & \multicolumn{2}{c}{PAMAP2}                    \\
 epochs         & Acc(\%)               & MF1(\%)                    & Acc(\%)                  & MF1(\%)                    & Acc(\%)                  & MF1(\%)                    \\ \midrule
1                    & 69.03 $\pm$ 0.93          & 70.30 $\pm$ 0.67          & \textbf{89.80 $\pm$ 1.18} & \textbf{89.71 $\pm$ 1.41} & \textbf{67.43 $\pm$ 5.56} & \textbf{61.57 $\pm$ 6.72} \\
2                    & \ul{69.78 $\pm$ 1.24}    & \ul{70.68 $\pm$ 0.56}    & \ul{89.67 $\pm$ 0.45}    & \ul{89.49 $\pm$ 0.43}    & \ul{66.88 $\pm$ 3.52}    & \ul{61.21 $\pm$ 5.94}    \\
4                    & \textbf{71.92 $\pm$ 0.35} & \textbf{71.41 $\pm$ 0.37} & 88.47 $\pm$ 0.52          & 88.45 $\pm$ 0.52          & 65.35 $\pm$ 4.09          & 60.03 $\pm$ 5.15          \\
8                    & 69.38 $\pm$ 1.39          & 70.16 $\pm$ 0.47          & 87.80 $\pm$ 0.10          & 87.61 $\pm$ 0.28          & 64.45 $\pm$ 7.72          & 58.14 $\pm$ 9.05    \\\bottomrule      
\end{tabular}%
\caption{Sensitivity test on the number of warm-up epochs}
\label{tab:warmup}
\end{table*}

\begin{table*}
\centering
\begin{tabular}{ccccccc}
\toprule
 & \multicolumn{2}{c}{SleepEDFx}           & \multicolumn{2}{c}{UCI-HAR}             & \multicolumn{2}{c}{PAMAP2}                 \\
$N_{pair}$       & Acc(\%)               & MF1(\%)                & Acc(\%)               & MF1(\%)                & Acc(\%)               & MF1(\%)                   \\ \midrule
2000   & 70.52 $\pm$ 1.56       & \ul{70.84 $\pm$ 1.03} & 87.52 $\pm$ 1.84       & 87.28 $\pm$ 1.93       & \ul{66.71 $\pm$ 5.68} & \textbf{61.59 $\pm$ 7.27} \\
4000 & \textbf{71.92 $\pm$ 0.35} & \textbf{71.41 $\pm$ 0.37} & \textbf{89.80 $\pm$ 1.18} & \textbf{89.71 $\pm$ 1.41} & \textbf{67.43 $\pm$ 5.56} & \ul{61.57 $\pm$ 6.72} \\
8000   & \ul{70.68 $\pm$ 1.14} & 70.83 $\pm$ 0.45       & \ul{88.07 $\pm$ 1.19} & \ul{87.88 $\pm$ 1.36} & 65.20 $\pm$ 6.38       & 59.22 $\pm$ 7.35  \\\bottomrule    
\end{tabular}%
\caption{Sensitivity test on $N_{pair}$.}
\label{tab:param_N_pair}
\end{table*}

\begin{table*}
\centering
\begin{tabular}{ccccccc}
\toprule
         & \multicolumn{2}{c}{SleepEDFx}     & \multicolumn{2}{c}{UCI-HAR} & \multicolumn{2}{c}{PAMAP2}        \\
Max iter & Acc(\%)                 & MF1(\%)            & Acc(\%)           & MF1(\%)            & Acc(\%)                 & MF1(\%)            \\ \midrule
100      & \ul{70.91 $\pm$ 0.67} & 70.66 $\pm$ 0.97 & 89.55 $\pm$ 0.64 & 89.46 $\pm$ 0.89 & \ul{66.10 $\pm$ 4.26} & 59.99 $\pm$ 5.54 \\
200 & \textbf{71.92 $\pm$ 0.35} & \ul{71.41 $\pm$ 0.37}    & \ul{89.80 $\pm$ 1.18}    & \ul{89.71 $\pm$ 1.41}    & \textbf{67.43 $\pm$ 5.56} & \textbf{61.57 $\pm$ 6.72} \\
400 & 71.74 $\pm$ 0.52          & \textbf{71.42 $\pm$ 0.36} & \textbf{89.95 $\pm$ 0.45} & \textbf{89.88 $\pm$ 0.64} & 65.67 $\pm$ 4.11          & \ul{60.33 $\pm$ 5.52}   \\\bottomrule
\end{tabular}%
\caption{Sensitivity test on GMM maximum fitting iterations.}
\label{tab:hyperparam_maxiter}
\end{table*}

\begin{table*}
\centering
\begin{tabular}{ccccccc}
\toprule
Segment & \multicolumn{2}{c}{SleepEDFx}                 & \multicolumn{2}{c}{UCI-HAR}             & \multicolumn{2}{c}{PAMAP2}                    \\
Length  & Acc(\%)                 & MF1(\%)            & Acc(\%)           & MF1(\%)            & Acc(\%)                 & MF1(\%)                    \\ \midrule
2       & \ul{70.23 $\pm$ 0.91}    & 71.06 $\pm$ 0.65          & \textbf{89.91 $\pm$ 0.66} & \textbf{89.79 $\pm$ 0.83} & \textbf{67.93 $\pm$ 6.90} & \textbf{62.84 $\pm$ 8.57} \\
4       & \textbf{71.92 $\pm$ 0.35} & \textbf{71.41 $\pm$ 0.37} & \ul{89.80 $\pm$ 1.18}    & \ul{89.71 $\pm$ 1.41}    & \ul{67.43 $\pm$ 5.56}    & \ul{61.57 $\pm$ 6.72}    \\
8       & 70.08 $\pm$ 1.91          & \ul{71.24 $\pm$ 1.47}    & 88.84 $\pm$ 1.92          & 88.77 $\pm$ 1.98          & 65.76 $\pm$ 6.48          & 59.73 $\pm$ 7.29  \\\bottomrule
\end{tabular}%
\caption{Sensitivity test on segment length.}
\label{tab:hyperparam_seg_len}
\end{table*}

\subsubsection{Effect of Warm-up Epochs}

We tune the number of epochs used for warm-up, as shown in Table~\ref{tab:warmup}. PAMAP2 and UCI-HAR achieves the highest performance when there is only 1 epochs of warm-up, while SleepEDFx achieve the best performance with 4 epochs, so we use this setup in our main experiments. Such variation across datasets is possibly because of the size of the datasets, and the dataset with more samples requires more epochs of warm-up.

\subsubsection{Effects of Prior-related Hyperparameters}

We evaluate sensitivity to three hyperparameters related to prior GMM fitting: the number of sampled pairs $N_\mathrm{pair}$, the maximum number of GMM fitting iterations, and the segment length. As shown in Tables~\ref{tab:param_N_pair} and~\ref{tab:hyperparam_maxiter}, model performance is generally robust across the tested values of $N_\mathrm{pair}$ and the maximum number of GMM iterations. Since $N_\mathrm{pair}=4000$ has the strongest overall performance and $200$ and $400$ GMM iterations produce comparable results, we use $N_{pair}=4000$ and a maximum of $200$ iterations for computational efficiency. Table~\ref{tab:hyperparam_seg_len} shows that segment lengths of $2$ and $4$ yield comparable performance overall. We use a segment length of 4 because it performs best on SleepEDFx while remaining competitive on UCI-HAR and PAMAP2.




\end{document}